\pdfoutput=1
\documentclass[a4paper,conference]{IEEEtran}
\IEEEoverridecommandlockouts

\usepackage[T1]{fontenc}
\usepackage{xcolor, colortbl, array, enumitem, pifont, makecell}
\usepackage{newtxtext, newtxmath}

\usepackage{cite}
\usepackage{amsmath}
\usepackage{algorithmic}
\usepackage{graphicx}
\usepackage{eso-pic}
\usepackage{textcomp}
\usepackage{multirow}
\usepackage{multicol}
\usepackage[utf8]{inputenc}
\usepackage{booktabs}
\usepackage{xurl}
\usepackage{dblfloatfix}
\usepackage{placeins}
\usepackage{rotating}
\usepackage{array}
\usepackage{listings}
\usepackage{mdframed}
\usepackage{booktabs}
\usepackage{tabularx}

\mdfdefinestyle{qaStyle}{ backgroundcolor=white,
linewidth=0.5pt, linecolor=black,
innertopmargin=10pt, innerbottommargin=10pt, innerleftmargin=15pt, innerrightmargin=15pt, roundcorner=0pt
}

\lstdefinestyle{promptstyle}{ basicstyle=\ttfamily\scriptsize, breaklines=true,
breakatwhitespace=false, columns=fullflexible, keepspaces=true, frame=single,
framerule=0.3pt, xleftmargin=0.6em, xrightmargin=0.6em, showstringspaces=false, tabsize=2,
moredelim=[is][\bfseries]{|}{|} }

\def\BibTeX{{\rm B\kern-.05em{\sc i\kern-.025em b}\kern-.08em T\kern-.1667em\lower.7ex\hbox{E}\kern-.125emX}}

\begin{document}
    \title{When Does Contrastive Distillation Help? Contrastive Learning Strategy and Student Architecture in Dialogue Summarization}
    \makeatletter
    \newcommand{\linebreakand}{%
    \end{@IEEEauthorhalign} \hfill\mbox{}\par \mbox{}\hfill\begin{@IEEEauthorhalign}
    }
    \makeatother

    \author{
    \IEEEauthorblockN{1\textsuperscript{st} Fadhlan Nazhif Azizy}
    \IEEEauthorblockA{\textit{School of Electrical Engineering} \\ \textit{and Informatics} \\ \textit{Bandung Institute of Technology}\\ Bandung, Indonesia\\ fadhlannazhif5@gmail.com}
    \and
    \IEEEauthorblockN{2\textsuperscript{nd} Ahmad Rizki}
    \IEEEauthorblockA{\textit{School of Electrical Engineering} \\ \textit{and Informatics} \\ \textit{Bandung Institute of Technology}\\ Bandung, Indonesia\\ amrizdev@gmail.com}
    \and
    \IEEEauthorblockN{3\textsuperscript{rd} Ayu Purwarianti}
    \IEEEauthorblockA{\textit{School of Electrical Engineering} \\ \textit{and Informatics} \\ \textit{Bandung Institute of Technology}\\ Bandung, Indonesia\\ ayu@stei.itb.ac.id}
    \linebreakand
    \IEEEauthorblockN{4\textsuperscript{th} Muhammad Fadhil Amri}
    \IEEEauthorblockA{\textit{AI Team}\\
    \textit{PT Qiscus Tekno Indonesia}\\
    Yogyakarta, Indonesia\\ fadhil.amri@qiscus.com}
    \and
    \IEEEauthorblockN{5\textsuperscript{th} Ganjar Widiatmansyah}
    \IEEEauthorblockA{\textit{AI Team}\\
    \textit{PT Qiscus Tekno Indonesia}\\ Yogyakarta, Indonesia\\ ganjar@qiscus.com}
    \and
    \IEEEauthorblockN{6\textsuperscript{th} Evan Purnama}
    \IEEEauthorblockA{\textit{Chief Technology Officer}\\
    \textit{PT Qiscus Tekno Indonesia}\\ Yogyakarta, Indonesia\\ e@qiscus.com}
    }

    \AddToShipoutPictureBG*{\AtPageLowerLeft{\put(0,14){\makebox[\paperwidth]{\parbox{0.86\paperwidth}{\centering\fontsize{6}{7}\selectfont \copyright~2026 IEEE. Personal use of this material is permitted. Permission from IEEE must be obtained for all other uses, in any current or future media, including reprinting/republishing this material for advertising or promotional purposes, creating new collective works, for resale or redistribution to servers or lists, or reuse of any copyrighted component of this work in other works. Accepted version of the paper published in Proc. 2026 13th International Conference on Advanced Informatics: Concepts, Theory and Applications (ICAICTA), pp.~1--6. DOI: \url{https://doi.org/10.1109/ICAICTA72237.2026.11811729}}}}}}
\maketitle

    \begin{abstract}
        Contrastive distillation from large language model teachers has emerged as an effective method for training small language models on dialogue summarization tasks. However, prior work has primarily evaluated this approach on encoder-decoder student models with fixed training resources, leaving its dependencies on training strategy and student architecture largely unexamined. We conduct an empirical investigation of LLM as teacher contrastive distillation along these two axes. First, we evaluate margin based contrastive learning across four resource configurations on BART-Base, applying pairwise Wilcoxon signed rank tests to assess statistical robustness. Second, we extend the comparison to a decoder only student (Qwen2.5-0.5B) under the canonical configuration. Our analysis reveals that the benefit of contrastive learning over standard finetuning is resource dependent: it emerges robustly only under sufficient data and training duration, where contrastive learning trades lexical overlap for semantic quality gains. The architectural extension reveals that the decoder only student exhibits differential sensitivity to contrastive objectives, margin variants achieve competitive performance on coherence, BERTScore, and consistency but do not yield the same broad improvements observed in the encoder-decoder model.
    \end{abstract}


    \section{Introduction}

    \par Dialogue summarization condenses multi-turn conversations into concise representations of their key content, supporting downstream uses such as agent handovers and escalation triage \cite{Feigenblat2021}, as well as quality monitoring in customer service settings \cite{Lin2021}. Unlike single-document summarization, dialogue summarization must handle viewpoint conflicts across multiple speakers and shifting topics compared to news-style text \cite{Lin2021}, making the task substantially more challenging for standard summarization approaches \cite{Tang2022}. Producing such summaries manually imposes a substantial writing workload on human agents \cite{Feigenblat2021}, and human-authored reference summaries themselves are costly to collect at scale \cite{Liu2019}, motivating automatic approaches.

    \par LLMs summarize well but are impractical for low-latency deployment due to memory, latency, and infrastructure cost \cite{Xu2025}. Small Language Models (SLMs) offer a deployable alternative, with knowledge distillation (KD) from an LLM teacher as the standard transfer method \cite{Jey2025, Liu2024}, often augmented with contrastive learning (CL) to push students beyond plain MLE finetuning using negative summaries \cite{Cao2021, Tang2022, Jey2025}.

    \par While prior work has established that contrastive distillation improves smaller models \cite{Jey2025, Liu2024}, it consistently applies the objective on top of an MLE-warmed representation and evaluates almost exclusively on encoder-decoder architectures, leaving unknown whether the contrastive signal alone can guide representation learning from a pretrained state, or whether its success is tied to the encoder-decoder bottleneck and prior MLE grounding. As the field shifts toward instruction-tuned decoder-only SLMs, investigating this dependency is crucial.

   \par This work investigates these dependencies through an empirical study of contrastive distillation, building upon the framework by \cite{Jey2025}. We examine two previously unaddressed factors: (1) training strategies, comparing contrastive learning applied after MLE warmup (Margin Half) versus directly from the pretrained model (Margin Full), and (2) student architectures, comparing an encoder-decoder (BART-Base) with a decoder-only model (Qwen2.5-0.5B). Experiments are conducted on the MultiWOZ 2.2 dataset \cite{Budzianowski2020}. To support reproducibility, our codebase adapted from \cite{Jey2025} is publicly available on GitHub \cite{azizy2026slmcs}.

    \begin{figure*}[t]
    \centering
    \includegraphics[width=0.8\textwidth]{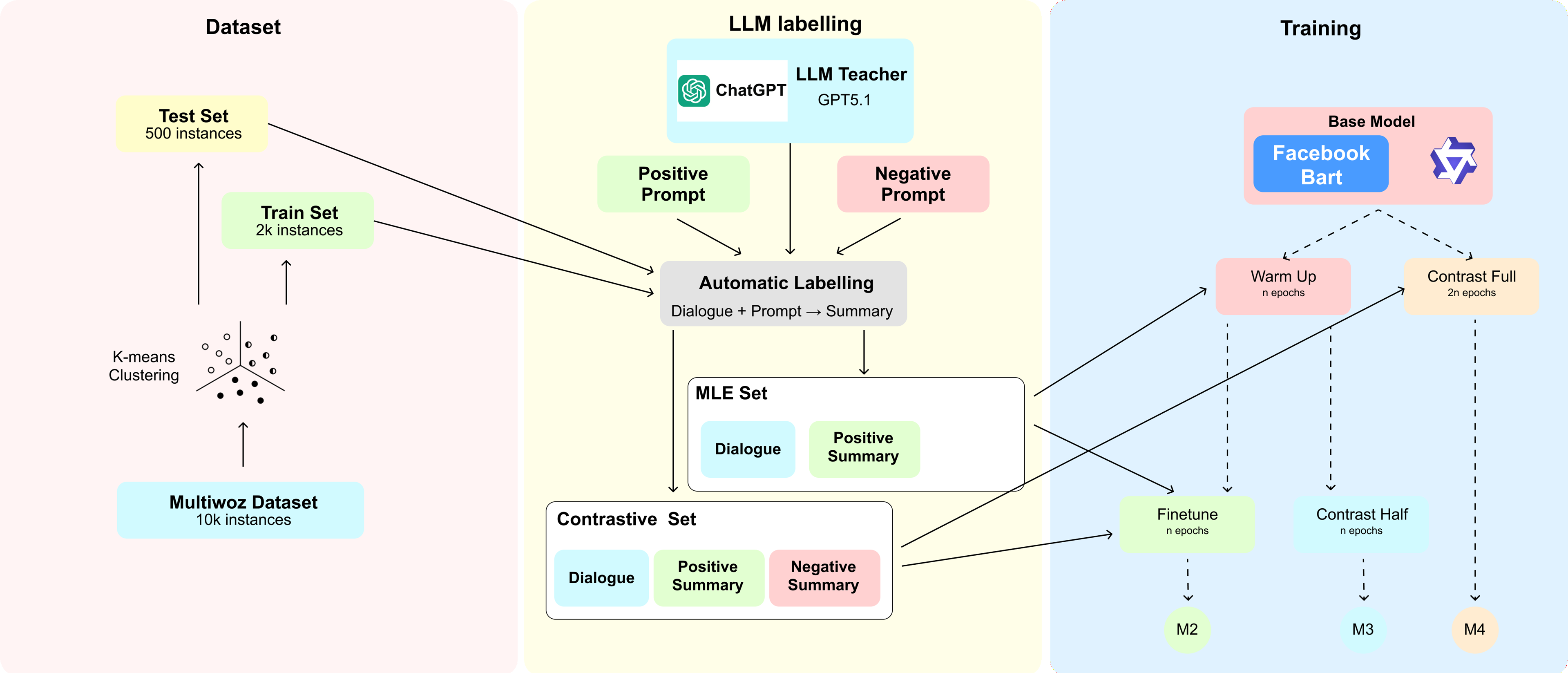}
    \caption{Overview of the end to end pipeline. The framework consists of three main stages: (1) dataset preparation utilizing K-means clustering on the MultiWOZ dataset; (2) automatic labeling via a Teacher LLM with positive and negative prompts to generate Maximum Likelihood Estimation (MLE) and contrastive sets; and (3) the training phase, where the base model undergoes finetuning and contrastive learning strategies.}
    \label{fig:research_flow}
    \end{figure*}

    \section{Related Work}

    \par Knowledge Distillation (KD) transfers capabilities from large teacher models to smaller, deployable students. Recent summarization work explores symbolic KD, where LLMs generate structured training signals rather than soft probability distributions. \cite{Jey2025} employ zero-shot LLM prompting to generate factually consistent (positive) and inconsistent (negative) summaries, training student models (BART, PEGASUS, Flan-T5) via contrastive objectives that surpass strong baselines relying on complex data augmentation, while preserving coherence, fluency, and relevance.

    \par Contrastive learning (CL) trains models to distinguish between similar and dissimilar samples by pulling positive representations closer and pushing negative representations farther apart in the latent space. Beyond margin-based formulations, candidate-ranking approaches such as SimCLS \cite{liu-liu-2021-simcls} reframe summarization as a reference-free quality estimation problem, selecting the best candidate from multiple generated summaries via contrastive scoring. In text summarization, margin based contrastive loss enforces a predefined separation between positive and negative samples, activating only when the margin constraint is violated, and has been widely adopted in conjunction with cross entropy training for sequence generation \cite{Cao2021, Tang2022, Jey2025}.

    \par Although Large Language Models (LLMs) excel at summarization, their massive computational footprint limits real time deployment in production Customer Service (CS) environments \cite{Xu2025}. Small Language Models (SLMs) offer a viable alternative; for instance, SLMs under 4B parameters can match 70B LLMs in relevance and consistency while generating more concise summaries \cite{Xu2025}. Traditional encoder-decoder models like BART \cite{lewis2020} separate input comprehension from generation, whereas modern decoder-only architectures like Qwen \cite{Qwen2025} optimize for instruction following. Broader comparisons between these two architectural families for abstractive summarization exist \cite{frisoni2025prism}, but they evaluate models trained under standard maximum likelihood objectives rather than contrastive learning. However, prior contrastive learning-based knowledge distillation (KD) studies \cite{Jey2025, Liu2024} have focused almost exclusively on encoder-decoder students, leaving the behavior of decoder only architectures under contrastive distillation unexplored. This gap is not unique to dialogue summarization: even in adjacent domains such as clinical report summarization, decoder-only distillation remains comparatively rare relative to encoder-decoder approaches \cite{rusnachenko2025decoder}.

    \section{Methodology}
    \label{section_meth}

    Our framework consists of three stages dataset preparation, automatic labeling via a teacher LLM, and student training as illustrated in Fig. \ref{fig:research_flow}.
    \begin{figure*}[!t]
    \centering
    \scriptsize
    \setlength{\tabcolsep}{8pt}
    \renewcommand{\arraystretch}{1.2}

    \begin{tabular}{@{}
      p{0.36\textwidth}
      !{\vrule}
      p{0.26\textwidth}
      !{\vrule}
      p{0.28\textwidth}
    @{}}
    \toprule

    \parbox[t]{\linewidth}{\raggedright%
      \textbf{Source Dialogue}\\[4pt]
      \textbf{User:} Hi I am looking to get some info on the aylesbray lodge guest house.\\[3pt]
      \textbf{Agent:} The Aylesbury is a moderately priced 4 star hotel on the south side of town. Would you like the phone number, or a room, perhaps?.\\[3pt]
      \textbf{User:} : Great. Book me that for 2 nights starting from saturday for just myself.\\[3pt]
      \textbf{Agent:} I'm sorry there are no rooms available for that hotel for the nights you want, would you like me to try something else?.\\[3pt]
      \textbf{User:} How about 1 night starting from Saturday?.\\[3pt]
      \textbf{Agent:} That worked. Your reference number for the reservation is VDL0A0ID . Can I help you with anything else?.\\[3pt]
      \textbf{User:} That's all I needed. Thanks.\\[3pt]
      \textbf{Agent:} Thank you, goodbye.%
    }

    &

    \parbox[t]{\linewidth}{\raggedright%
      \textbf{Positive Prompt} $P^{+}$\\[3pt]
      \textit{You are an information extraction system. Summarize the following dialogue and extract the key information into the following structured format: User Profile: <brief description of the user> Problem: <main issue described> Resolution: <Concise bullet points of key actions, final decision and outcomes only. Merge the related points and outcome. Max 5 bullets.> Dialogue:\{Dialogue\} }%
    }

    &

    \parbox[t]{\linewidth}{\raggedright%
      \textbf{Positive Summary} \\[4pt]
      \textbf{User Profile:} A solo traveler seeking moderately priced 4-star accommodation in the south side of town.\\[3pt]
      \textbf{Problem:} The user wants information about and a booking at Aylesbray Lodge Guest House for a stay starting on Saturday.\\[3pt]
      \textbf{Resolution:}\\
      \quad-- Provided hotel details: moderately priced 4-star guest house on the south side of town.\\
      \quad-- Attempted to book 2-night stay from Saturday for 1 person; no availability for requested dates.\\
      \quad-- Adjusted request to 1-night stay from Saturday for 1 person at the same guest house.\\
      \quad-- Reference: \texttt{VDL0A0ID}.%
    }
    \\[1.5ex]
    \addlinespace[4pt]

    \bottomrule
    \end{tabular}

    \caption{%
     Example of a source dialogue and the positive prompt--summary pair produced by the Teacher LLM.
    }
    \label{fig:pipeline}
\end{figure*}

    \subsection{Dataset}
    \par We use MultiWOZ 2.2 \cite{Budzianowski2020}, a large-scale, multi-domain, task-oriented dialogue dataset comprising 10,438 human-to-human conversations across five service domains (hotel, restaurant, taxi, train, attraction), each following a structured turn-taking pattern between a user expressing service requests and an agent providing assistance. We select MultiWOZ because its structure---users articulating specific needs and agents working toward concrete resolutions---mirrors customer service dialogues, making it a reasonable proxy for the broader CS summarization task.

    \subsection{Data Sampling Strategy}
    \par Generating positive and negative summaries through LLM inference incurs substantial computational cost and API token consumption. To balance label quality with resource efficiency, we sample a representative subset of dialogues rather than labeling the full MultiWOZ corpus. The sampling procedure applies k-means clustering (k = 25) over dialogue embeddings obtained from sentence-transformers/all-MiniLM-L6-v2 to group semantically similar dialogues. From each cluster, we sample 80 dialogues for the training set and 20 dialogues for the test set, using equal allocation across clusters rather than allocation proportional to cluster size. This approach preserves the diversity of dialogue patterns while ensuring that both common and less frequent interaction types are represented, reducing sampling bias and improving the student model's generalization ability. A total of 2,000 dialogues from the training set were used for model training. For evaluation, 500 dialogues were sampled from the MultiWOZ test set following the same per-cluster allocation. Reference summaries for these test set were generated using the teacher LLM and manually reviewed to ensure factual consistency and improve conciseness before being used as the ground truth for model evaluation.

    \subsection{Teacher and Student Models}
    \par We use GPT-5.1 as the teacher model for generating positive and negative reference summaries. The teacher is queried in a zero shot manner using a structured prompt template, without any task specific finetuning. GPT-5.1 is selected for its strong dialogue understanding capabilities and its ability to produce structured outputs that conform to predefined formats.

    \par We evaluate two architecturally distinct SLMs as students. BART-Base \cite{lewis2020} is a 139M parameter encoder-decoder model with a context window of 1,024 tokens, widely adopted as a baseline for sequence to sequence summarization tasks. Qwen2.5-0.5B \cite{Qwen2025} is a 490M parameter decoder only model with a 32,768 token context window and strong multilingual instruction following capabilities. Both models fall within the SLM (<4B parameters) suitable for production deployment \cite{Xu2025}.

    We adopt the LLM as teacher contrastive distillation pipeline of \cite{Jey2025} but introduce a novel criterion for negative summaries. Instead of inducing factual inconsistencies, our negatives remain factually grounded but focus solely on non actionable procedural pleasantries, intentionally omitting the core problem and resolution. This addresses a complementary failure mode: summaries that are faithful yet uninformative due to prioritizing conversational scaffolding over substantive content. Positive summaries, conversely, extract the user's intent, problem, and resolution. Both utilize identical structural templates to ensure the contrastive signal strictly isolates content selection over surface form (see Fig. \ref{fig:pipeline}).

    \subsection{Training Schemes}
    \par For an input dialogue $x$ paired with a positive summary $y^+$ and a negative summary $y^-$, both generated by the teacher, The training objective is adapted from \cite{Jey2025}, it combines a standard maximum likelihood term with a margin based contrastive term:
    \begin{equation}
    \mathcal{L} = \mathcal{L}_{\text{MLE}} + \alpha \cdot \mathcal{L}_{\text{margin}}
    \end{equation}
    where the MLE term maximizes the likelihood of the positive summary:
    \begin{equation}
    \mathcal{L}_{\text{MLE}} = -\log P_\theta(y^+ \mid x)
    \end{equation}
    and the margin term enforces a separation $\gamma$ between the log-probabilities assigned to positive and negative summaries, activating only when the margin constraint is violated:
    \begin{equation}
    \mathcal{L}_{\text{margin}} = \max\left(0,\ \gamma - \log P_\theta(y^+ \mid x) + \log P_\theta(y^- \mid x)\right)
    \end{equation}
    The conditional probability $P_\theta(y \mid x)$ takes the same functional form across student  architectures: for the encoder-decoder student it factorizes as $\prod_t P_\theta(y_t \mid y_{<t})$, while for the decoder only student it is computed via causal next token prediction over the concatenated sequence $[x; y]$ with log-probabilities summed only over the $y$ positions.
    \par The four training strategies share this objective and differ only in their use of MLE warmup and contrastive learning:

    \begin{itemize}

    \item \textbf{Warmup (m1)}. A short MLE finetuning stage that produces an intermediate checkpoint without training to saturation. This variant is reported as an internal baseline that isolates the effect of partial supervised learning.
    \item \textbf{Finetune (m2)}. Standard MLE finetuning continued from the Warmup checkpoint until convergence. This represents the conventional knowledge distillation baseline against which contrastive variants are compared.
    \item \textbf{Margin Half (m3)}. Contrastive learning with the margin contrast objective, initialized from the Warmup checkpoint. This variant evaluates whether contrastive learning benefits from prior MLE based representation grounding.
    \item \textbf{Margin Full (m4)}. Contrastive learning with the margin contrast objective applied directly to the pretrained student model, without an MLE warmup stage. This variant evaluates whether contrastive learning alone is sufficient as a training signal.

    \end{itemize}

    \begin{table}[!t]
    \centering
    \caption{Model Experiment Configurations}
    \label{tab:experiment_configurations}
    \setlength{\tabcolsep}{3pt}
    \begin{tabular}{cccc}
    \toprule
    \textbf{Experiment} & \textbf{Epochs per} & \textbf{Number of} & \textbf{Max Input} \\
    \textbf{Name}       & \textbf{Model}      & \textbf{Data Instances} & \textbf{Length} \\
    \midrule
    E1 & 5  & 600  & 250 Tokens \\
    E2 & 5  & 2000 & 250 Tokens \\
    E3 & 10 & 2000 & 250 Tokens \\
    E4 & 10 & 2000 & 350 Tokens \\
    E5 & 10 & 2000 & 350 Tokens \\
    \bottomrule
    \end{tabular}
    \end{table}

    \begin{table}[!t]
    \centering
    \caption{Result on Training Configuration}
    \label{tab:R1}

    \setlength{\tabcolsep}{4pt}
    \begin{tabular}{llccccccc}
    \toprule
    \textbf{Exp.} & \textbf{Model} & \textbf{R1} & \textbf{BS} & \textbf{CO} & \textbf{RE} & \textbf{FL} & \textbf{CS} & \textbf{AS} \\
    \midrule
    \multirow{4}{*}{E1}
        & m1 & 0.585 & \textit{0.909} & 0.811 & 0.745 & 0.770 & \textit{0.854} & 0.664 \\
        & m2 & \textit{0.594} & \textit{0.909} & 0.820 & \textit{0.768} & 0.773 & 0.852 & \textit{0.709} \\
        & m3 & 0.566 & 0.905 & \textit{0.826} & 0.756 & \textit{0.796} & 0.846 & 0.705 \\
        & m4 & 0.574 & 0.905 & 0.813 & 0.750 & 0.786 & 0.843 & 0.686 \\
    \midrule
    \multirow{4}{*}{E2}
        & m1 & 0.608 & \textit{0.911} & 0.826 & 0.794 & 0.789 & 0.859 & 0.724 \\
        & m2 & \textit{0.614} & 0.911 & 0.852 & 0.823 & 0.804 & 0.865 & 0.745 \\
        & m3 & 0.604 & 0.908 & 0.857 & 0.826 & \textit{0.813} & 0.867 & \textit{0.747} \\
        & m4 & 0.610 & 0.910 & \textit{0.858} & \textit{0.830} & 0.802 & \textit{0.873} & 0.740 \\
    \midrule
    \multirow{4}{*}{E3}
        & m1 & 0.613 & 0.911 & 0.862 & 0.825 & 0.804 & 0.866 & 0.740 \\
        & m2 & \textit{0.621} & \textit{0.912} & 0.880 & 0.842 & 0.819 & 0.876 & 0.760 \\
        & m3 & 0.604 & 0.911 & 0.889 & 0.889 & \textit{0.833} & \textit{0.880} & \textit{0.777} \\
        & m4 & 0.610 & 0.911 & \textit{0.895} & \textit{0.860} & 0.827 & 0.879 & 0.759 \\
    \midrule
    \multirow{4}{*}{E4}
        & m1 & 0.621 & \textbf{0.913} & 0.870 & 0.844 & 0.794 & 0.874 & 0.775 \\
        & m2 & 0.624 & \textbf{0.913} & 0.860 & 0.839 & 0.806 & 0.879 & 0.787 \\
        & m3 & 0.615 & 0.911 & \textbf{0.896} & \textbf{0.884} & \textbf{0.836} & \textbf{0.892} & \textbf{0.800} \\
        & m4 & \textbf{0.626} & \textbf{0.913} & 0.882 & 0.865 & 0.817 & 0.883 & 0.785 \\
    \bottomrule
    \addlinespace
    \multicolumn{9}{l}{\footnotesize *Note: R1: rouge1, BS: BERTScore\_f1, CO: coherence,} \\
    \multicolumn{9}{l}{\footnotesize \phantom{*Note: }RE: relevance, FL: fluency, CS: consistency, AS: align\_score.} \\
    \multicolumn{9}{l}{\footnotesize \phantom{*Note: }Bold: best result across all configurations (E1--E4). Italic: best} \\
    \multicolumn{9}{l}{\footnotesize \phantom{*Note: }result within the same configuration (m1--m4).}
    \end{tabular}
    \end{table}

    \subsection{Evaluation Metrics}
    \label{sec:eval_metrics}

    \par To assess summary quality across multiple dimensions, we employ four complementary evaluation frameworks: ROUGE \cite{lin-2004-rouge}, which measures n-gram overlap between the generated and reference summaries; BERTScore \cite{zhang2020bertscoreevaluatingtextgeneration}, which computes similarity at the contextualized embedding level rather than the surface token level; UniEval \cite{Zhong2022}, a unified Boolean QA framework from which we report four linguistic quality dimensions---coherence (logical structure and continuity across turns), relevance (coverage of essential source information), fluency (grammatical correctness), and consistency (factual agreement with the source); and AlignScore \cite{Zha2023}, a dedicated factual consistency metric that detects hallucinations and contradictions beyond what UniEval's consistency dimension captures.

    \begin{table*}[!t]
    \caption{Pairwise statistical significance (Wilcoxon signed rank test).
Each cell lists metrics where the indicated model significantly outperforms
its counterpart ($p<0.05$, shown in parentheses); a dash (--) denotes no
significant difference. Metric abbreviations follow Table \ref{tab:R1}.}
    \label{tab:wilcoxon}
    \centering
    \begin{tabularx}{\textwidth}{
        l
        *{6}{>{\raggedright\arraybackslash}X}
    }
    \toprule
    \multirow{2}{*}{\textbf{Exp.}}
        & \multicolumn{2}{c}{\textbf{M2 vs. M3}}
        & \multicolumn{2}{c}{\textbf{M2 vs. M4}}
        & \multicolumn{2}{c}{\textbf{M3 vs. M4}} \\
    \cmidrule(lr){2-3} \cmidrule(lr){4-5} \cmidrule(lr){6-7}
        & \textbf{M2 wins} & \textbf{M3 wins}
        & \textbf{M2 wins} & \textbf{M4 wins}
        & \textbf{M3 wins} & \textbf{M4 wins} \\
    \midrule
    E1
        & \makecell[tl]{R1 ($1.5\!\times\!10^{-19}$),\\ BS ($5.8\!\times\!10^{-15}$)}
        & FL ($0.0031$)
        & \makecell[tl]{R1 ($1.5\!\times\!10^{-12}$),\\ BS ($2.2\!\times\!10^{-15}$),\\ AS ($0.0082$)}
        & --
        & --
        & R1 ($0.0207$) \\
    \midrule
    E2
        & \makecell[tl]{R1 ($2.2\!\times\!10^{-5}$),\\ BS ($1.9\!\times\!10^{-5}$)}
        & --
        & --
        & --
        & --
        & \makecell[tl]{R1 ($0.0397$),\\ BS ($0.00252$)} \\
    \midrule
    E3
        & BS ($0.00764$)
        & \makecell[tl]{FL ($0.017$),\\ AS ($0.0226$)}
        & --
        & --
        & AS ($0.00255$)
        & -- \\
    \midrule
    E4
        & \makecell[tl]{R1 ($0.0121$),\\ BS ($0.000958$)}
        & \makecell[tl]{CO ($0.00142$),\\ FL ($1.2\!\times\!10^{-6}$),\\ CS ($0.000435$),\\ RE ($8.9\!\times\!10^{-5}$)}
        & --
        & \makecell[tl]{CO ($0.0236$),\\ RE ($0.019$)}
        & \makecell[tl]{FL ($0.00066$),\\ CO ($0.0044$),\\ AS ($0.0282$)}
        & \makecell[tl]{R1 ($0.00371$),\\ BS ($0.0266$)} \\
    \bottomrule
    \end{tabularx}
\end{table*}

    \section{Experiments and Results}
    \label{exp_res}

    \par This section presents two studies: Section \ref{exp1} examines how training configuration (data size, duration, context length) affects the benefit of contrastive learning over MLE finetuning on BART-Base; Section \ref{exp2} evaluates whether this generalizes across architectures by comparing BART-Base with the decoder-only Qwen2.5-0.5B under the canonical configuration.

    \subsection{Experiment on Training Configuration}
    \label{exp1}

    \par We train BART-Base under four configurations that progressively scale up data, training duration, and context length, as summarized in Table \ref{tab:experiment_configurations}. Configuration E1 serves as a low resource baseline, using a 600-instance stratified subsample of the 2,000-instance training set that preserves the same per-cluster proportions as the full set. Configurations E2 and E3 isolate the effects of data size and training duration; Configuration E4 additionally extends the maximum input context from 250 to 350 tokens to accommodate longer dialogues. All four training schemes (Warmup, Finetune, Margin Half, Margin Full) are evaluated under each configuration.

    \par The descriptive results in Table \ref{tab:R1} and the Wilcoxon signed rank tests in Table \ref{tab:wilcoxon} indicate that the effectiveness of contrastive learning is strongly dependent on the available training resources. Under the low resource setting (E1), conventional MLE finetuning (\emph{Finetune}) remains the more reliable approach, while applying the margin based contrastive objective directly (\emph{Margin Full}) does not produce statistically significant improvements. As the amount of training data and training duration increase (E3 and E4), however, \emph{Margin Half} significantly outperforms \emph{Finetune} (p < 0.05) on the majority of semantic quality metrics, including Coherence, Relevance, Consistency, and AlignScore.

    \par Across all experiments, \emph{Margin Half} achieves the strongest overall performance despite lower ROUGE and BERTScore scores, highlighting a trade-off in which MLE-warmed contrastive learning favors semantic quality over lexical overlap under sufficient training resources.

    \subsection{Experiment on Student Architecture}
    \label{exp2}

    \begin{table}[!t]
    \centering
    \caption{Result on Student Architecture}
    \label{tab:R2}

    \setlength{\tabcolsep}{4pt}
    \begin{tabular}{llccccccc}
    \toprule
    \textbf{Exp.} & \textbf{Model} & \textbf{R1} & \textbf{BS} & \textbf{CO} & \textbf{RE} & \textbf{FL} & \textbf{CS} & \textbf{AS} \\
    \midrule
    \multirow{4}{*}{E4}
    & m1 & 0.621 & \textbf{0.913} & 0.870 & 0.844 & 0.794 & 0.874 & 0.775 \\
    & m2 & 0.624 & \textbf{0.913} & 0.860 & 0.839 & 0.806 & 0.879 & 0.787 \\
    & m3 & 0.615 & 0.911 & \textbf{0.896} & \textbf{0.884} & \textit{0.836} & \textbf{0.892} & \textbf{0.800} \\
    & m4 & \textbf{0.626} & \textbf{0.913} & 0.882 & 0.865 & 0.817 & 0.883 & 0.785 \\
    \midrule
    \multirow{4}{*}{E5}
    & m1 & 0.478 & 0.882 & 0.871 & \textit{0.847} & \textbf{0.862} & 0.806 & \textit{0.756} \\
    & m2 & \textit{0.574} & 0.898 & 0.832 & 0.801 & 0.818 & 0.830 & 0.734 \\
    & m3 & 0.546 & 0.896 & 0.874 & 0.827 & 0.793 & 0.857 & 0.712 \\
    & m4 & 0.554 & \textit{0.899} & \textit{0.880} & 0.837 & 0.789 & \textit{0.860} & 0.750 \\
    \bottomrule
    \addlinespace
    \multicolumn{9}{l}{\footnotesize *Note: R1: rouge1, BS: BERTScore\_f1, CO: coherence,} \\
    \multicolumn{9}{l}{\footnotesize \phantom{*Note: }RE: relevance, FL: fluency, CS: consistency, AS: align\_score.}
    \end{tabular}
    \end{table}

    \begin{table}[!t]
    \caption{Format Compliance and Abstractiveness}
    \label{tab:R3}
    \centering
    \small
    \setlength{\tabcolsep}{3pt}
    \begin{tabular}{llcccccc}
    \toprule
    Exp. & Model & Profile Strict & All-3 & dens & Nov-1 \\
    \midrule
    \multirow{4}{*}{E4}
    & m1 & \textbf{1} & 0.65  & 1.87 & 0.38 \\
    & m2 & \textbf{1} & 0.76  & 1.79 & 0.40 \\
    & m3 & 0 & 0.80  & 1.81 & 0.40 \\
    & m4 & 0 & 0.82  & 1.83 & 0.40 \\
    \midrule
    \multirow{4}{*}{E5}
    & m1 & 0.61 & 0.57  & \textbf{1.04} & \textbf{0.63} \\
    & m2 & 0.99 & \textbf{0.99}  & 1.31 & 0.57 \\
    & m3 & \textbf{1} & 0.96  & 1.28 & 0.55 \\
    & m4 & 0.99 & 0.98  & 1.33 & 0.55 \\
    \bottomrule
    \end{tabular}
    \\[3pt]
    {\footnotesize *Profile Strict: proportion of outputs containing the exact ``User Profile:''; All-3: presence of all three required sections (User Profile, Problem, Resolution); Dens.: extractive density where higher values indicate more verbatim copying from the source dialogue and lower values indicate more paraphrasing \cite{grusky-etal-2018-newsroom}; Nov-1: novel unigram ratio, the proportion of unigrams in the summary that do not appear in the source.}
    \end{table}

    \par We compare the two student architectures under the canonical configuration (E4 for BART-Base and E5 for Qwen2.5-0.5B) along two complementary axes: quality metrics that capture content fidelity, and structural properties that capture alignment with the reference template and distribution.

    \par Table~\ref{tab:R2} presents the quality metrics under the canonical configuration. Unlike BART, which clearly benefits from Margin Half across semantic metrics, Qwen responds to the contrastive objective more passively. No single variant dominates Qwen: standard Finetune (m2) yields the highest ROUGE, Warmup (m1) leads in Fluency and AlignScore, while Margin Full (m4) remains competitive only on BERTScore, Coherence, and Consistency. Across other metrics, the contrastive objective is largely inert for Qwen, showing neither substantial gains nor degradation. This performance gap suggests that Qwen's instruction-tuned pretraining, while maintaining fluency and coherence, is less responsive to margin-based contrastive distillation for structured summarization than traditional encoder-decoder architectures.

    \par To complement these content-oriented metrics, Table~\ref{tab:R3} additionally reports four structural metrics: Profile Strict, the proportion of outputs containing the exact ``User Profile:'' header; All-3, the presence of all three required sections (User Profile, Problem, Resolution); extractive density, where higher values indicate more verbatim copying from the source dialogue and lower values indicate more paraphrasing~\cite{grusky-etal-2018-newsroom}; and the novel unigram ratio (Nov-1), the proportion of unigrams in the summary that do not appear in the source.

    \par Table~\ref{tab:R3} reveals a pattern that complements Table~\ref{tab:R2}:
    whereas BART leads on content oriented metrics, Qwen exhibits substantially
    stronger format compliance. Qwen consistently preserves the strict
    ``User Profile:'' header across Finetune and Margin variants ($\geq 0.99$),
    while BART loses it entirely under both Margin variants, substituting shorter
    forms such as ``Profile:''. Qwen also achieves higher full section presence
    and is systematically more abstractive, with higher novel unigram ratios and
    lower extractive density, indicating that it paraphrases the dialogue rather
    than copying it verbatim.

    \par Taken together, the architectural difference is multidimensional: BART produces content closer to the reference (higher ROUGE, BERTScore, AlignScore) but undershoots section completeness and header conformance, whereas Qwen with Margin training trades content fidelity for template adherence---achieving near-perfect header preservation, higher section completeness, and a more abstractive style.

    \section{Conclusion}

    We presented an empirical study of LLM as teacher contrastive
    distillation for dialogue summarization across two factors prior work
    had left fixed: the training strategies and the student architecture. We
    find that the benefit of margin based contrastive learning over MLE
    finetuning is resource dependent, emerging only under sufficient data
    and training duration, where it trades lexical overlap for semantic
    quality gains and that it does not transfer uniformly across student
    types: the decoder only student (Qwen2.5-0.5B) responds more passively
    than the encoder-decoder student (BART-Base), favoring format
    compliance and abstractiveness over the broad semantic gains seen in
    BART. These results suggest the effectiveness of contrastive
    distillation is contingent on both training resources and the student's representational characteristics.

    This study has several limitations. First, our architectural comparison confounds student architecture with parameter count and pretraining regime: BART-Base (139M parameters) and Qwen2.5-0.5B (490M parameters) differ not only in whether they are encoder-decoder or decoder-only, but also in scale and pretraining corpus. Consequently, the differential sensitivity to contrastive distillation observed cannot be attributed to architecture alone, and future work should compare architecturally matched students of similar size to isolate this factor. Second, our evaluation relies exclusively on automatic metrics; subjective human evaluation was not conducted due to resource and time constraints, and would help validate whether the semantic quality gains attributed to contrastive learning are perceptible to end users. Future work should incorporate human judgments and extend this analysis to additional decoder-only model families to assess the generality of our findings.
    \bibliographystyle{IEEEtran}
    \bibliography{ref}
\end{document}